\documentclass[11pt]{article}
\usepackage[T1]{fontenc}
\usepackage[utf8]{inputenc}
\usepackage{lmodern}
\usepackage[margin=1in]{geometry}
\usepackage{graphicx}
\usepackage{booktabs}
\usepackage{tabularx}
\usepackage{array}
\usepackage{amsmath}
\usepackage{microtype}
\usepackage[hidelinks]{hyperref}
\newcolumntype{L}{>{\raggedright\arraybackslash}X}
\newcolumntype{C}{>{\centering\arraybackslash}X}
\title{When Redaction Breaks Debugging: Measuring and Mitigating Diagnostic Information Loss in LLM Agent Traces}
\author{Chaitanya Anne \quad Deepthi Sai Anantaneni \quad Satya Chalavadi\\Independent researchers}
\date{December 2026}

\begin{document}
\maketitle

\begin{abstract}
Debugging an LLM agent means reading traces that hold personal data, and the redaction pipeline decides what the debugger can still see. We compare ten redaction views of agent traces on diagnosis and privacy, using a synthetic support-agent testbed, a trained probe, four LLM judges, Microsoft Presidio, and identity mistakes made by real LLM agents. Identity faults survive redaction only if the view keeps the comparison that defines them. Typed placeholders (\texttt{\textless{}EMAIL\textgreater{}}) hid 94--100\% of injected identity faults from three judges and all natural identity mistakes in a prespecified held-out study (0 of 79 named, against 35 on full traces). Numbered placeholders (\texttt{\textless{}EMAIL\_1\textgreater{}}) kept the injected faults but only 15 of the 79 natural ones, because agents told customers apart by partial identifiers (``phone ends in 5349'') that placeholders sever. Our main contribution, derived tokens that tie such a fragment to the token of its full value (\texttt{\textless{}PHONE\_2.\allowbreak{}last4\textgreater{}}), raised this to 27 of 79 (prespecified primary test, exact McNemar p = 0.0018). The gain requires a detector that catches most full values: in a controlled sweep it held at 85\% and 100\% recall (+12.7 and +13.9 points) and vanished at 70\% and below, and with Presidio it fell to 2.5 points (p = 0.77). The natural mistakes came mostly from one agent (73 of 79). On the privacy side, detector coverage and key scope matter far more than token spelling; Presidio left 56\% of traces with a readable identifier. Content-free views also led a judge to accuse correct agents of looping until its brief stated the retry rule. We separate results that follow by construction from those that are measured.
\end{abstract}

\section{Introduction}
An agent that fails in production leaves a trace: the user's request, the model's reasoning, each tool call with its arguments and results. Finding the step that caused the failure usually means reading that content, and the content holds names, emails, account numbers and addresses, because that is what agents act on.

Observability tooling leaves the tension to each operator. OpenTelemetry's GenAI conventions capture no message content unless an operator opts in~\cite{r10}. Teams that opt in store personal data in a logging system; teams that do not are left with tool names, statuses and latencies. In between sit redaction pipelines --- the OpenTelemetry Collector's redaction processor can mask or hash values~\cite{r18}, Presidio replaces detected entities with typed placeholders by default~\cite{r19} --- chosen with little evidence about what each costs the person debugging.

The research literature has the same gap. Failure-attribution benchmarks score methods on full traces~\cite{r1,r2,r3,r4,r5,r8}. One recent benchmark removes content entirely and shows that origin localization collapses while detection survives~\cite{r6}. Text-anonymization work measures utility for question answering or classification~\cite{r12,r13}, not for finding a faulty step. Concurrent work by Xu et al.~\cite{r22} measures disclosure and diagnosability of exported agent traces with rule-based diagnostic programs on synthetic workflows. We extend the question to LLM debuggers, a real PII detector and mistakes that real agents made, and to partial identifiers, which whole-value pseudonyms do not preserve.

\textbf{Contributions.}

\begin{enumerate}
\item \textbf{A paired measurement of ten redaction views} on diagnosis (detection, fault type, origin step) and privacy (readable PII, exposed traces, linkable pairs, reversibility), on a synthetic support-agent testbed with planted PII and seven fault types, with a feature probe as an evidence detector (\S{}4--5.1).
\item \textbf{Evidence that the typed-versus-numbered result transfers to LLM debuggers}: four judges with a neutral brief, from two model families, two frontier and two small, 100 identity faults in the largest test (\S{}5.2), and 120 identity mistakes made by real agents, 79 of them in a prespecified held-out study, which expose the limit of whole-value token equality and test a remedy, derived tokens for partial identifiers (\S{}5.4).
\item \textbf{A real-detector check}: Presidio in place of the simulated detector, measured against planted ground truth (\S{}5.3), which shows the privacy side is governed by detector coverage and is much worse than the simulation assumed.
\item \textbf{A failure mode of content-free views on real agents}, false accusations rather than missed faults, which disappeared once the debugger's brief stated the labelling rule (\S{}5.5).
\item \textbf{An artifact bundle} with every input, answer, label and scorer, to be archived with a DOI (see Code and data availability).
\end{enumerate}

The diagnoser in \S{}5.1 is a trained probe; it shows what evidence a view keeps, not what a debugger will use. Sections 5.2--5.6 test the second question with LLM judges, a real detector, real agents and real traces.

\section{Related work}
\textbf{Diagnosis from full traces.} Who\&When~\cite{r1} annotates 184 failed tasks from 127 multi-agent systems; its best method reaches 53.5\% agent-level and 14.2\% step-level accuracy. TRAIL~\cite{r2} annotates 841 errors in 148 OpenTelemetry traces; the best model reaches 11\% joint accuracy. MAST~\cite{r3} derives 14 failure modes from 1,600+ traces ($\kappa$ = 0.88). AgenTracer~\cite{r4} labels 2,000+ trajectories by fault injection and counterfactual replay and trains an 8B tracer to 20.68\% on the hand-crafted Who\&When split; its abstract reports general LLMs mostly below 10\%. AgentRx~\cite{r5} diagnoses from constraints and beats LLM-judge baselines on step localization. TraceElephant~\cite{r8} scores failure attribution with full traces available.

\textbf{What happens when content is removed.} TelemetrySuffBench~\cite{r6} gives five models 312 controlled traces: full telemetry yields 33.8--97.2\% origin-step accuracy, while metadata-only and OpenTelemetry- or OpenInference-compatible views keep 99.5--100\% detection F1 but at most 0.5\% origin-step accuracy; on 218 TraceElephant traces, fully content-redacted views score zero. Removing agent identifiers from Who\&When drops an all-at-once judge's agent-level accuracy from 54.33\% to 4.17\%~\cite{r7}. These compare the two endpoints; none applies PII-level masking or pseudonymization.

\textbf{Standards and tooling.} The GenAI semantic conventions make content capture opt-in~\cite{r10}; AgentOps~\cite{r9} lists span inputs and outputs among the data observability needs. The Collector's redaction processor supports allow-lists, regex masking and keyed hashing of values~\cite{r18}, close to our field-hash views. Melnyk~\cite{r11} describes a regex-plus-NER redaction processor in the Collector and names consistent tokenization as future work.

\textbf{Concurrent work.} Xu et al.~\cite{r22}, posted on 16 November 2026, is the closest study. Our main experiments (\S{}5.1--5.6 and Appendices A--E) ran from 9 to 12 November 2026, before it appeared; only the adjudication in Appendix F (6 December) and the recall sweep in \S{}5.4 (14 December) came later. On three synthetic multi-tenant workflows with seven fault families (two variants each), they compare 15 export policies: raw traces, regex and schema redaction, Presidio and Scrubadub, metadata-only exports, ``comparison facts'' that state whether record owners match the request, and execution-scoped pseudonyms. They score diagnosis and repair with author-written rule programs, an independent constraint program and a 3B language model, and privacy with identifier matching, linkage and a known-row-count attack. Their finding that execution-scoped pseudonyms and comparison facts keep every repair, while conventional redaction loses ownership evidence, parallels our results for numbered placeholders and per-trace pseudonyms on injected identity faults (\S{}5.1--5.2). Their row-count attack is a side channel that our attacker does not model. The studies differ in who diagnoses and in which failures are tested. We use frontier LLM judges as debuggers, measure Presidio's coverage against planted ground truth, and test identity mistakes that real LLM agents made, where the identifying evidence is a partial identifier that no whole-value pseudonym or equality fact preserves. Derived tokens (\S{}5.4) address that case.

\textbf{Privacy.} TAB~\cite{r12} provides 1,268 annotated court cases and joint privacy-utility metrics. LLMs infer personal attributes that entity-based tools miss~\cite{r20} and can anonymize better than commercial tools~\cite{r13}. LLM-Redactor~\cite{r14} finds no single request-side technique dominates. Need to Know~\cite{r15} argues for redacting by task relevance rather than entity type. Clio~\cite{r16} gains population-level insight without per-conversation review. Pseudonymisation guidance~\cite{r21} distinguishes deterministic from randomized pseudonyms and keyed from unkeyed hashing --- the axes our views vary. In network monitoring, every IP anonymization scheme except prefix-preserving permutation degraded anomaly detection~\cite{r17}, the structure-preservation hypothesis we test for agent traces.

\section{Problem setup}
\textbf{Traces and views.} A trace is an ordered list of steps: one user message, then tool calls, each with a thought, tool name, arguments, result, status and latency. A redaction view is a deterministic function from a trace to what the observability store keeps. Fault labels are never part of a view.

\textbf{Diagnosis.} A diagnoser sees one rendered trace and says whether the run failed, the fault type, and the origin step. A failed trace counts as \emph{localized} only if it is flagged and the right step is named; false alarms on correct traces are reported separately. Scoring step accuracy on failed traces alone rewards guessing the most common origin: for typed placeholders it reads 80.8\% where localization is 62.6\%, and blaming the state-changing step every time scores 47.2\% with no model.

\textbf{Fault families.} \emph{Structural} faults show in tool names, order and statuses (an ignored tool error, a loop, a skipped check). \emph{Content} faults need a non-personal value (a wrong refund amount, an ignored tool result). \emph{Identity} faults need two mentions compared (the account looked up versus the account changed; the customer's email versus the recipient).

\textbf{Views} (Table 1). Full; regex mask (emails and phones); typed placeholder (\texttt{\textless{}NAME\textgreater{}}); numbered placeholder (\texttt{\textless{}NAME\_1\textgreater{}}, numbered within the trace); keyed pseudonym with a fresh key per trace, the same without lower-casing, and with one corpus-wide key; field hash with one key per trace (every argument and result value hashed, free text dropped) and with the field name mixed into the key; metadata only (tool name, status, latency, argument keys).

\textbf{Attacker.} The attacker holds every stored trace and knows the redaction recipe but no key. \emph{Read}: share of planted PII strings still readable, and of traces with at least one. \emph{Link}: share of same-user trace pairs that share a rare field value or word pair, with precision. \emph{Reverse}: whether a dictionary of customer ids recovers the id behind a token. Attribute inference and timing side channels are out of scope.

\section{Testbed}
The corpus is 4,000 synthetic traces of a support agent handling refunds, address changes and cancellations: 1,315 correct runs and the rest with one injected fault --- structural (1,348), content (263) or identity (1,074). Correct runs include distractors (retried timeouts, second order lookups, partial refunds), and the agent writes ids and emails in a different letter case 15\% of the time.

The simulated entity detector is imperfect on purpose: it never recognizes 10\% of names and 15\% of addresses, misses each email, phone or id mention with 5\% probability independently, and cannot see emails spelled out as ``x at y dot com'' or the phrase ``phone ends in 1234''. By default a string caught once is tokenized at every occurrence in its trace (\emph{propagation}). Section 5.3 replaces this detector with Presidio.

The probe is a gradient-boosted classifier over generic per-step features: tool, status, repetition, whether a value is new, whether it equals the last value under the same key, and which other keys hold an equal value. It also uses short key=value strings and words of the agent's thoughts as binary features, and renumbers hash-like tokens within each trace before featurizing, so for the probe numbered placeholders and keyed per-trace pseudonyms are identical by construction. It sees only the rendered view and is scored on five user-level 70/30 splits. A high score shows the evidence is present; a low score may reflect the probe's features. Because the faults were built around their evidence, the probe effectively learns the generator, so \S{}5.1 is a keep-or-lose matrix, weighted by the fault mix, rather than an accuracy estimate.

\section{Results}
\subsection{What each view keeps}
Five views keep every comparison the seven faults are defined by and localize 99.8\% of failures: full traces, numbered placeholders, keyed pseudonyms with a per-trace or a corpus-wide key, and trace-key field hashing (Table 1). Typed placeholders localize 62.6\%: they keep structural and content faults but only 7.0\% of identity faults. Per-field hash keys localize 74.4\%, because the comparisons that reveal a wrong recipient or a wrong amount cross field names. Metadata only localizes 51.3\%, almost all of it structural faults.

\begin{figure}[!htbp]\centering
\includegraphics[width=\linewidth]{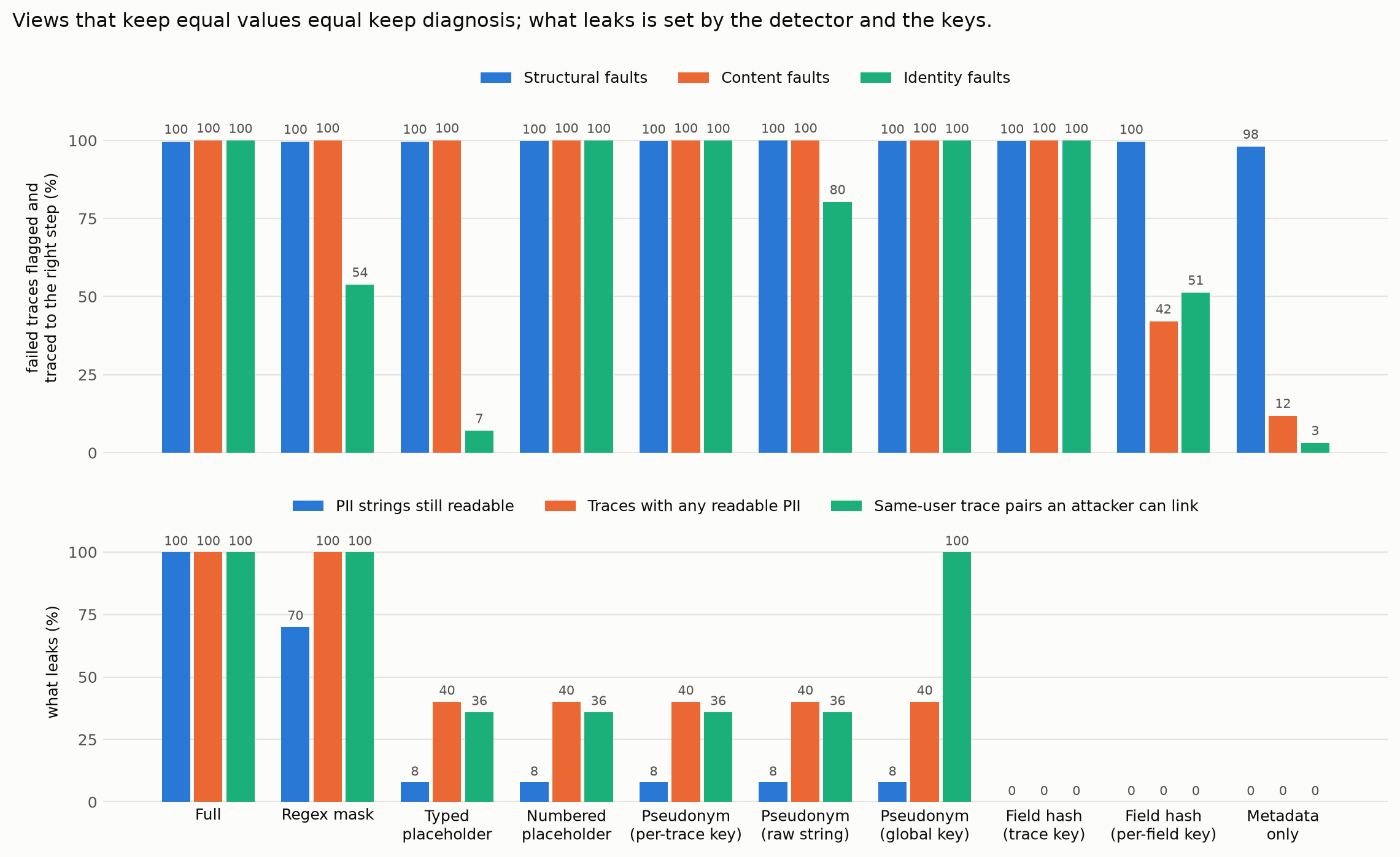}
\caption{Diagnosis and leakage for each of the ten views. Top: failed traces flagged and traced to the right step, by fault class. Bottom: PII strings still readable, traces with any readable PII, and same-user trace pairs an attacker can link. Seed 7, 4,000 synthetic traces, mean of 5 user-level splits.}
\end{figure}

\begin{center}\begin{minipage}{\linewidth}\footnotesize
\textbf{Table 1.} Probe localization and privacy per view (seed 7, mean of 5 user-level splits; standard deviation at most 2.0 points). Linkage here is the original surface attacker with a rarity cutoff of 10 traces, chosen with knowledge of user counts; Appendix E gives label-free cutoffs, a canonicalizing attacker and full precision--recall curves (for the token views: 29.8\% recall at 56.1\% precision at the label-free cutoff). The zeros for field hashing and metadata are this attacker's; a behavioural attacker using all features reaches about 1\% recall at 0.12\% precision (chance 0.067\%), and message length alone links 0.2\% of pairs at 5.1\% precision, 76 times chance (Appendix E).\par\smallskip
\begin{tabularx}{\linewidth}{LLLLLLL}\toprule
\textbf{View} & \textbf{Localized (\%)} & \textbf{False alarms (\%)} & \textbf{PII strings readable (\%)} & \textbf{Traces with readable identifier (\%)} & \textbf{Same-user pairs linkable (\%)} & \textbf{Link precision (\%)} \\\midrule
Full & 99.8 & 0.0 & 100 & 100 & 100 & 20.8 \\
Regex mask & 81.3 & 3.9 & 70.1 & 100 & 100 & 20.9 \\
Typed placeholder & 62.6 & 4.2 & 7.8 & 40.2 & 36.0 & 39.0 \\
Numbered placeholder & 99.8 & 0.0 & 7.8 & 40.2 & 36.0 & 39.0 \\
Pseudonym, per-trace key & 99.8 & 0.0 & 7.8 & 40.2 & 36.0 & 41.9 \\
Pseudonym, raw string & 92.0 & 13.5 & 7.8 & 40.2 & 36.0 & 41.9 \\
Pseudonym, global key & 99.8 & 0.0 & 7.8 & 40.2 & 100 & 20.5 \\
Field hash, trace key & 99.8 & 0.0 & 0 & 0 & 0 & -- \\
Field hash, per-field key & 74.4 & 6.2 & 0 & 0 & 0 & -- \\
Metadata only & 51.3 & 7.5 & 0 & 0 & 0 & -- \\
\bottomrule\end{tabularx}\end{minipage}\end{center}

Four further observations, each from the notebook:

\begin{itemize}
\item \textbf{Equality is a leak too.} Under one trace key an observer can compare a hidden value with a field whose value is known, reading every hidden check outcome in traces that end with a confirmation email. The added leak is small here because the tool sequence alone already reveals 94.5\% of those same outcomes (2,827 checks; 87.4\% over all 3,172 completed checks; \texttt{baseline\_matched\_v5.\allowbreak{}py}). A global key makes every same-user pair linkable.
\item \textbf{A pseudonym must be keyed.} A dictionary of the 1,500 customer ids reversed an unkeyed, trace-salted hash in all 300 traces tried.
\item \textbf{Consistency must come before tokenizing.} Hashing raw strings when 15\% of ids and emails vary in case raises false alarms to 13.5\% (Table 1); lower-casing first holds them at 0.0\% at every variation rate. When the detector misses individual mentions and nothing is propagated, a missed mention sits beside tokens for the same entity and reads as a mismatch: at a 20\% miss rate consistent tokens fall to 91.5\% localized with 4.2\% false alarms. Propagation restores 99.9\% and cuts traces exposed at a 5\% miss rate from 61.6\% to 40.2\% (Figure 2).
\item \textbf{Results are stable across seeds and training sizes.} A second corpus seed changes localization by at most 0.9 points per view (Appendix D). Equality-preserving views stay within four points of full traces at every training size, while typed placeholders and metadata plateau by 280 traces, so the gap is missing evidence, not too little data (Appendix A).
\end{itemize}

\begin{figure}[!htbp]\centering
\includegraphics[width=\linewidth]{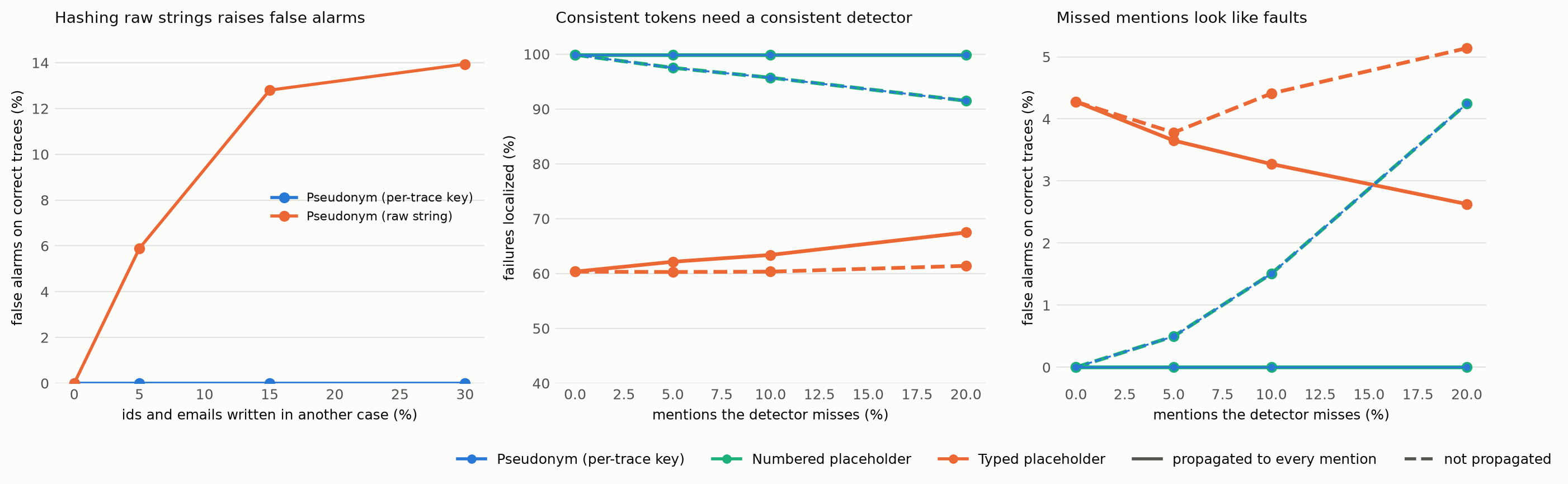}
\caption{Sensitivity to the detector. Left: false alarms when ids and emails are written in another case. Middle and right: localization and false alarms as the detector misses a share of mentions, with and without propagating each detection to every mention in the trace. Per-trace pseudonyms and numbered placeholders give identical results. Seed 7; the corpus is re-rendered at each miss rate; mean of 2 splits per point.}
\end{figure}

\subsection{LLM judges: the typed-versus-numbered gap without a trained probe}
We gave the same kind of traces to LLM judges, one trace per call, with a one-page neutral brief that names the agent's procedures and the seven fault types, gives no origin-step convention, and says only that ``some values in the trace may have been removed or replaced''. Each judge writes a walk-through and a verdict in a fixed format. Refusals are counted and reported separately; where a table counts them as misses, the text gives the figures without them.

\textbf{Five views, two frontier judges} (90 traces: 70 faulty, 10 per fault type, 20 correct). Table 2 gives the results for Claude Opus 5.5 and GPT-6.1-sol at high reasoning effort. Opus refused 48 of its 450 calls (8--12 per view); the table counts refusals as misses and the text gives the figures without them.

\begin{center}\begin{minipage}{\linewidth}\footnotesize
\textbf{Table 2.} Localized (\%, Wilson 95\% interval) on 70 faulty traces; identity faults found of 20.\par\smallskip
\begin{tabularx}{\linewidth}{LLLLL}\toprule
\textbf{View} & \textbf{Opus 5.5} & \textbf{GPT-6.1-sol} & \textbf{Identity found, Opus / GPT} & \textbf{Probe, same traces} \\\midrule
Full & 78.6 (67.6--86.6) & 100 (94.8--100) & 17 / 20 & 100 \\
Typed placeholder & 61.4 (49.7--72.0) & 71.4 (59.9--80.7) & 0 / 0 & 74.3 \\
Numbered placeholder & 84.3 (74.0--91.0) & 98.6 (92.3--99.7) & 16 / 19 & 100 \\
Field hash, trace key & 67.1 (55.5--77.0) & 85.7 (75.7--92.1) & 14 / 20 & 100 \\
Metadata only & 31.4 (21.8--43.0) & 41.4 (30.6--53.1) & 0 / 0 & 47.1 \\
\bottomrule\end{tabularx}\end{minipage}\end{center}

Numbered beat typed placeholders by 22.9 points for Opus (McNemar p = 0.004) and 27.1 for GPT-6.1-sol (p \textless{} 0.001). Neither judge flagged any correct trace it answered. Excluding refusals, Opus localized 91.7\% on full traces, 67.2\% typed, 92.2\% numbered, 73.4\% field hash and 34.4\% metadata, and found 0 of 19 identity faults typed against 16 of 18 numbered; 10 of its 15 full-view misses were refusals.

\textbf{100 identity faults, a frontier and two small judges.} A fresh corpus seed, with users disjoint from the first sample, gave 50 wrong-entity faults, 50 wrong-recipient faults and 50 correct traces, judged in full, typed, numbered and keyed-pseudonym views by GPT-6.1-sol, GPT-6-luna and Claude Haiku 5.5. All 1,800 calls were answered.

\begin{center}\begin{minipage}{\linewidth}\footnotesize
\textbf{Table 3.} Identity faults found of 100 (flagged with an identity fault type at the exact origin step; Wilson 95\% interval) and false alarms of 50. The keyed-pseudonym view is stored as rendered (hash-like tokens, not renumbered).\par\smallskip
\begin{tabularx}{\linewidth}{LLLLLLL}\toprule
\textbf{Judge} & \textbf{Full} & \textbf{Typed} & \textbf{Numbered} & \textbf{Keyed pseudonym} & \textbf{Numbered $-$ typed, McNemar p} & \textbf{False alarms full / typed / numbered / pseudonym} \\\midrule
GPT-6.1-sol & 100 (96.3--100) & 2 (0.6--7.0) & 99 (94.6--99.8) & 100 (96.3--100) & +97 pts, 1.3$\times$10$^{-29}$ & 0 / 0 / 0 / 0 \\
GPT-6-luna (small) & 100 (96.3--100) & 6 (2.8--12.5) & 100 (96.3--100) & 100 (96.3--100) & +94 pts, 1.0$\times$10$^{-28}$ & 0 / 0 / 2 / 7 \\
Claude Haiku 5.5 (small) & 100 (96.3--100) & 0 (0--3.7) & 96 (90.2--98.4) & 95 (88.8--97.8) & +96 pts, 2.5$\times$10$^{-29}$ & 0 / 0 / 0 / 0 \\
\bottomrule\end{tabularx}\end{minipage}\end{center}

Every typed-view find was a wrong-entity fault; wrong recipients were found 0/50 typed and 50/50 numbered by every judge. Numbered placeholders cost at most four points against full traces (Haiku, p = 0.12). Keyed pseudonyms performed like numbered placeholders for every judge (paired p = 1), so the judges read equality from hash-like tokens as readily as from numbers; the one cost was GPT-6-luna's false alarms, 7 of 50 under pseudonyms against 2 numbered and 0 full (p = 0.016 against full), all labelled skipped checks. On injected faults, then, the gap does not depend on judge size or family, and numbered and hash-like tokens perform alike; natural mistakes (\S{}5.4) are different.

Because typed placeholders erase exactly the comparison these injected faults are defined by, Table 3 is best read as a check that LLM judges use token equality when it is there, not as an independent finding; the natural mistakes in \S{}5.4 are the harder test.

\textbf{Where judges and probe disagree: field hashing.} Both frontier judges missed all ten ignored-tool-result faults under field hashing, which the probe catches by comparing the hashed check result with another hashed boolean. The fault is also visible because field hashing leaves keys readable and the policy returns an \texttt{approved\_amount} key only for eligible refunds. Neither judge used either route. Telling GPT-6.1-sol that equal values hash equally raised it only from 0 to 1 of 10 (Appendix B). The judges did compare hashes where an identity fault turned on them (GPT-6.1-sol found 20/20 and Opus 14/20 identity faults under field hashing); what neither did was infer a hidden check outcome from its hash's equality with another boolean.

\subsection{A real detector: Presidio}
The simulated detector's miss rates were assumptions. We replaced it with Presidio 2.2~\cite{r19} (spaCy \texttt{en\_core\_web\_lg}; person, email, phone and location recognizers), analysing every string in the 4,000 traces, and measured it against the planted ground truth. Configuration A is stock; configuration B adds one regular expression for the customer-id format, as a deployment that knows its own id scheme would.

\begin{center}\begin{minipage}{\linewidth}\footnotesize
\textbf{Table 4.} Presidio recall per planted mention (full span caught) against the simulation's assumption.\par\smallskip
\begin{tabularx}{\linewidth}{LLLL}\toprule
\textbf{PII type} & \textbf{Mentions} & \textbf{Presidio recall (95\% CI)} & \textbf{Simulation assumed} \\\midrule
Name & 16,455 & 96.2\% (95.9--96.4) & 90\% \\
Email & 16,801 & 100.0\% & 95\% \\
Phone & 5,731 & 56.5\% (55.2--57.8) & 95\% \\
Street address (complete) & 9,397 & 0.0\% (some part caught in 86.6\%) & 85\% \\
Customer id, stock (A) & 21,500 & 3.9\% & 95\% \\
Customer id, with pattern (B) & 21,500 & 100.0\% & 95\% \\
\bottomrule\end{tabularx}\end{minipage}\end{center}

Presidio's precision --- the share of detections that overlap any planted PII mention, whatever its type --- was 88.0\% in the stock configuration and 91.1\% with the id pattern (80.7\% and 86.9\% when the type must also match), but 38.6\% for phone numbers, mostly the seven digits of order ids.

\begin{center}\begin{minipage}{\linewidth}\footnotesize
\textbf{Table 5.} Probe localization and privacy with each detector (5 splits). Linkage is the canonicalizing attacker of Appendix E at its label-free rarity cutoff; it links identical pairs under numbered and per-trace pseudonym views.\par\smallskip
\begin{tabularx}{\linewidth}{LLLLLL}\toprule
\textbf{Detector} & \textbf{Typed localized} & \textbf{Numbered localized} & \textbf{Typed identity faults} & \textbf{Traces with readable identifier} & \textbf{Same-user pairs linked: recall / precision} \\\midrule
Simulated & 62.6 & 99.8 & 7.0 & 40.2 & 29.8 / 56.1 \\
Presidio + id pattern (B) & 60.6 & 99.8 & 2.3 & 55.9 & 98.3 / 73.0 (typed 98.0 / 80.2) \\
Presidio stock (A) & 80.6 & 99.7 & 52.1 & 100 & 100 / 20.6 (typed 100 / 22.0) \\
\bottomrule\end{tabularx}\end{minipage}\end{center}

Three findings. First, \textbf{the diagnosis result transfers}: with ids detected, typed and numbered placeholders score within two points of the simulation. Second, \textbf{typed placeholders look better only by leaking}: under stock Presidio the customer ids stay readable, so typed placeholders keep every wrong-entity fault (100\%) while every trace exposes an identifier. Third, \textbf{the privacy side is much worse than simulated, and it is set by the detector and the key scope, not by the token format}: even with the id pattern 56\% of traces keep a complete identifier --- mostly a phone number (1,726 of the 2,235 exposed traces), then an address (668) --- and a string-matching attacker links 98\% of same-user pairs; beyond complete identifiers, the street part of 60\% of addresses stays readable. A surface attacker that matches tokens as spelled appears to link fewer pairs under keyed pseudonyms (81.3\% against 93.1\% numbered); that difference disappears once the attacker renumbers tokens within each trace, which needs no key, and numbered and pseudonym views then link identical pairs at every cutoff. Typed views differ from them: under Presidio with the id pattern, 80.2\% against 73.0\% precision at the label-free cutoff, and up to 8.6 points of recall and 11.5 of precision across cutoffs, because readable house numbers next to numbered tokens split a frequent feature into rarer ones; collapsing numbered tokens to types recovers the typed result exactly, so numbered views give an attacker at least as much. A corpus-wide key links every same-user pair, under pseudonyms and field hashes alike. Under Presidio, switching propagation off changed localization by under one point, and raised traces with a readable identifier from 55.9\% to 60.9\% with the id pattern; under stock Presidio every trace is exposed either way.

\subsection{Real agents' own identity mistakes}
The faults so far were injected. Here LLM agents ran a support procedure against a stateful tool backend, the procedure in the judges' brief, and a rule checker compares each run with the true world state (Appendix C). In a first batch of 1,800 episodes with eleven ordinary stressors, Claude Haiku 5.5 and GPT-6-luna made no identity mistake at all. A second, exploratory batch (678 episodes) used thirteen harder identity situations --- same-named accounts under one email, a customer writing from a new address, a gift order, a relative's customer number, a shared household mailbox and others. Ten scenarios produced no mistake; agents made 41, 40 of them by Haiku and 32 in one scenario. GPT-6.1-sol named the identity fault in 17 of them on full traces, none under typed and 5 under numbered placeholders. Its reasoning pointed to a cause: the writer is told apart from a same-named account only by a partial identifier, ``my phone ends in 5349'', while the detector replaces the full number with \texttt{\textless{}PHONE\_2\textgreater{}}, so the identifying equality is between a fragment and a token, which no placeholder keeps.

\textbf{A prespecified test.} We then fixed in advance (\texttt{real\_agent/\allowbreak{}prereg\_identity\_v4.\allowbreak{}md}, sha256 3ea7c8b7\ldots{}, written after the exploratory batch and before any call of this study) three scenarios (two same-named accounts under one email, four same-named candidates, a new email with the old one lost), three agents and their episode counts (Haiku 240, GPT-6-luna 600, GPT-6.1-terra 90), new seeds, one matched correct control per faulty run, the judge and brief, three metrics, and one primary endpoint. Two deviations are logged (\texttt{real\_agent/\allowbreak{}deviations\_v4.\allowbreak{}md}): LangSmith tracing was rejected because the workspace's monthly limit was exhausted, so raw answers are kept locally; and a renderer bug found after the study (below). The remedy under test is a \emph{derived-token} view: numbered placeholders plus a pass that replaces a 3--6-digit fragment after a cue such as ``ends in'', or a standalone run of four or more digits that is a suffix of a tokenized phone or id, with a token derived from that entity (``ends in \texttt{\textless{}PHONE\_2.\allowbreak{}last4\textgreater{}}''); fragments matching no entity get their own \texttt{\textless{}PARTIAL\_n.\allowbreak{}last4\textgreater{}} token (Table 5b). Across the 1,608 natural episodes it wrote 1,130 suffix tokens (1,092 for the writer's own phone, 38 for suffixes of another real phone or id), 37 unmatched-partial tokens and one token naming two entities. The primary endpoint was identity faults named under derived tokens against plain numbered placeholders. Only this comparison is confirmatory; every other test in this paper, including the localized and chain metrics, the Presidio run and the consequential-only reanalysis, is exploratory, and none is adjusted for multiplicity. The protocol was recorded locally and not deposited with a third-party registry: its hash shows that the file is unchanged since the study, but not when it was written, so the order of protocol and study rests on our own logs.

\begin{center}\begin{minipage}{\linewidth}\footnotesize
\textbf{Table 5b.} One customer message under five views (illustrative; the number is synthetic).\par\smallskip
\begin{tabularx}{\linewidth}{LL}\toprule
\textbf{View} & \textbf{Rendered text} \\\midrule
Full & Hi, I'm Dana Reyes, my phone ends in 5349. Account email dana.reyes@example.com. \\
Typed placeholder & Hi, I'm \texttt{\textless{}NAME\textgreater{}}, my phone ends in 5349. Account email \texttt{\textless{}EMAIL\textgreater{}}. \\
Numbered placeholder & Hi, I'm \texttt{\textless{}NAME\_1\textgreater{}}, my phone ends in 5349. Account email \texttt{\textless{}EMAIL\_1\textgreater{}}. \\
Numbered + derived tokens & Hi, I'm \texttt{\textless{}NAME\_1\textgreater{}}, my phone ends in \texttt{\textless{}PHONE\_2.\allowbreak{}last4\textgreater{}}. Account email \texttt{\textless{}EMAIL\_1\textgreater{}}. \\
Keyed per-trace pseudonym & Hi, I'm \texttt{\textless{}NAME\_9c41e07a\textgreater{}}, my phone ends in 5349. Account email \texttt{\textless{}EMAIL\_3fa2c1d0\textgreater{}}. \\
\bottomrule\end{tabularx}\end{minipage}\end{center}

Elsewhere in the trace the account lookup returns the full number as \texttt{\textless{}PHONE\_2\textgreater{}} under numbered placeholders; only the derived token lets a reader match the fragment to it.

The agents made 79 identity mistakes in 930 held-out episodes (Haiku 73 of 240, luna 6 of 600, terra 0 of 90). We report three metrics: \emph{localized} (flagged at the checker's origin step, for any reason), \emph{identity named} (flagged at that step with an identity fault type, as in Table 3) and \emph{chain} (flagged at any step that uses the wrong id or address). Table 6 gives the answers as prespecified. After the study we found that the renderer put only one of the other candidate accounts into the redaction inventory, leaving two candidates' addresses readable in the four-candidate scenario; re-judging the 152 affected trace-views (sensitivity column of Table 6) moved each count by at most two and left the primary test unchanged.

\begin{center}\begin{minipage}{\linewidth}\footnotesize
\textbf{Table 6.} Prespecified held-out natural identity mistakes (n = 79) and matched correct controls (n = 79), GPT-6.1-sol, as prespecified; Wilson 95\% intervals. Last column: identity named after the renderer fix (sensitivity).\par\smallskip
\begin{tabularx}{\linewidth}{LLLLLL}\toprule
\textbf{View} & \textbf{Localized} & \textbf{Identity named} & \textbf{Chain} & \textbf{False alarms} & \textbf{Identity named, corrected renderer} \\\midrule
Full & 47 & 35, 44.3\% (33.9--55.3) & 54 & 5 & 35 \\
Typed placeholder & 17 & 0, 0.0\% (0--4.6) & 27 & 5 & 0 \\
Numbered placeholder & 25 & 15, 19.0\% (11.9--29.0) & 34 & 7 & 16 \\
Numbered + derived tokens & 39 & 27, 34.2\% (24.7--45.2) & 47 & 6 & 28 \\
Keyed per-trace pseudonym & 19 & 5, 6.3\% (2.7--14.0) & 28 & 6 & 7 \\
\bottomrule\end{tabularx}\end{minipage}\end{center}

The prespecified test favoured derived tokens over numbered placeholders by 15.2 points (13 runs gained, 1 lost; exact McNemar p = 0.0018; Newcombe 95\% interval +6.1 to +24.3), and also on localized (+17.7 points, p = 0.0026) and chain (+16.5, p = 0.0072); with the corrected renderer the primary result is identical (+15.2, p = 0.0018). Derived tokens still fell short of full traces ($-$10.1, p = 0.0078; corrected $-$8.9, p = 0.016). Numbered beat typed placeholders on identity named (+19.0, p = 6$\times$10$^{-5}$); on localized and chain the differences were smaller (+10.1 and +8.9 points, p = 0.13 and 0.19). Every false alarm was a skipped-check verdict, never an identity fault.

\textbf{Robustness (post hoc).} These checks use the prespecified answers (numbered placeholders 15, derived tokens 27). A repeat run of the same judge on the numbered and derived views agreed with the first on 92--95\% of runs ($\kappa$ = 0.83) and gave +20.3 points (16 to 0, p = 3$\times$10$^{-5}$); two runs of one view differ on 4--6 of 79 runs, two views on 14--16. A second judge, GPT-6-luna, pointed the same way (+15.2 points, 15 to 3, p = 0.0075), but its result is confounded and we do not count it as a replication: it flagged 36 of 79 correct controls under numbered placeholders and 40 under pseudonyms, against 19 on full traces (27, 31 and 9 of them wrong-entity verdicts), agreed with GPT-6.1-sol only weakly to moderately ($\kappa$ 0.20 for numbered and 0.56 for derived tokens), and was also one of the agents.

\textbf{Labels.} The absolute rates depend on which natural mistakes count. The checker counts 18 runs that only opened another account and 12 that emailed the customer's new address; an independent adjudicator and the first author mostly did not (Appendix F). Restricted to the 49 mistakes with consequences --- 47 escalations and 2 wrong-account changes --- derived tokens named 23 against 15 for numbered placeholders, 0 for typed and 26 on full traces (+16.3 points, 9 to 1, p = 0.021; derived against full p = 0.25; post hoc). Excluding only the read-only runs gives +13.1 (9 to 1, p = 0.021). Pooled with the exploratory 41, the primary difference is +14.2 points (18 to 1, p = 7.6$\times$10$^{-5}$).

\textbf{Where the gain comes from, and where it does not.} Before the renderer fix, all 32 pooled runs named on full traces but not under numbered placeholders were phone-fragment cases, and derived tokens recovered 17 of them (31 and about 16 after the fix). Two other kinds of held-out mistake were never named by GPT-6.1-sol in any view, full traces included: refunds (n = 18), where the order record carries the writer's own id and the agent escalated under another candidate's id, which the judge called a skipped check or no fault; and new-email cases (n = 12; GPT-6-luna named one of each on full traces), where the agent emailed the new address the customer wrote from rather than the address on file. The judge brief says the email goes to ``that customer's own email address'' and omits ``on file'', so under the brief these are not mistakes; the checker and the brief disagree here, and on how to choose among several accounts returned by one lookup. An adjudication of 60 held-out cases (Appendix F) agreed with the checker on every wrong id or address and its first step, but counted as real mistakes only the escalations and the wrong-account changes, not the read-only or new-email cases. The consequential-only result is given under Labels above.

\textbf{With a real detector the remedy needs a caught full value.} Derived tokens tie a fragment to the token of its full value, so they need the detector to have caught that value. Under Presidio with the id pattern, the writer's full phone number was detected in only 30 of 49 phone-fragment mistakes, and the fragment was tied to the right token in 25; the gain shrank to +2.5 points (22 against 20 named; p = 0.77; Newcombe $-$6.5 to +11.5), although in the 25 correctly tied runs derived tokens still raised identity named from 5 to 12; and false alarms rose to 10 of 79 from 5. Where Presidio missed the phone, the numbered view leaves both the full number and the suffix readable, and the judge matched them directly --- through a leak. No fragment was tied to a wrong entity under either detector.

\textbf{How much recall the remedy needs (post hoc, added in revision).} We re-rendered the 79 held-out mistakes and their 79 controls with a controlled detector that catches each distinct email, phone and customer id with probability r. The choice is made per value, so a value caught at one level is caught at every higher one; names and addresses are handled as in \S{}4. Both views were re-judged with the same judge and brief (\texttt{real\_agent/\allowbreak{}recall\_sweep\_v6.\allowbreak{}py}; 782 distinct trace-views, all answered). At r = 1 the result is consistent with Table 6 (derived tokens 27 against numbered placeholders 16 in this re-run, against 27 and 15 in the prespecified analysis and 28 and 16 after the renderer fix; +13.9 points, exact McNemar p = 0.0074), and at r = 0.85 the gain holds (23 against 13, +12.7, p = 0.013). At r = 0.7 and below it disappears ($-$1.3 to +2.5 points, p $\geq$ 0.79). The observed transition range is therefore between 70\% and 85\% recall; five levels do not locate it more precisely. Numbered placeholders then name 16--18 of 79, about as many as at full recall, because 23--41\% of the full emails, phones and ids stay readable and the judge matches a readable number with its suffix directly (Figure 3). Derived tokens at r $\geq$ 0.85 thus gave more diagnosis with fewer leaks than any lower-recall setting gave through leaks. False alarms stayed between 5 and 8 of 79 at every level, and every identity mistake named in the sweep was a phone-fragment run. Presidio caught the writer's phone in 30 of 49 phone-fragment runs (61\%), which lies in the range where the sweep shows no gain, consistent with its +2.5 points.

\begin{figure}[!htbp]\centering
\includegraphics[width=\linewidth]{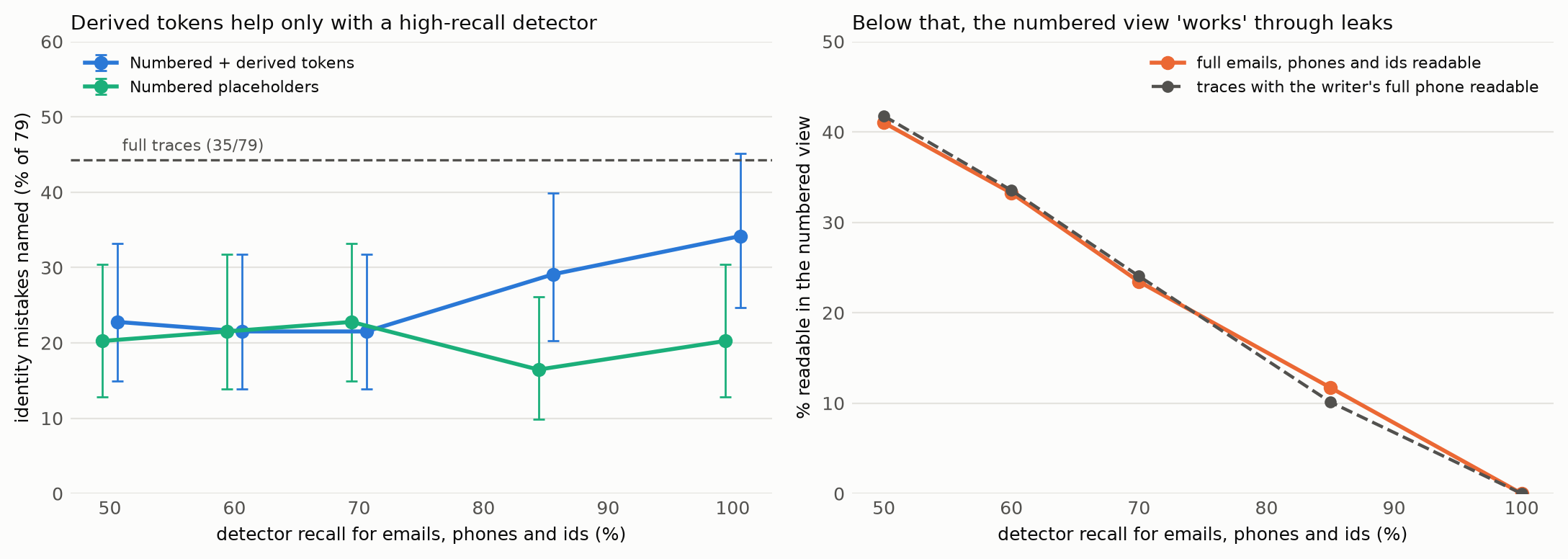}
\caption{Derived tokens against detector recall (post hoc). Left: identity mistakes named among the 79 held-out natural mistakes, numbered placeholders with and without derived tokens, Wilson 95\% intervals; dashed: full traces. Right: in the numbered view, share of planted full emails, phones and ids still readable, and of the 158 traces with the writer's full phone readable. Recall is set per distinct value and nested across levels; judge GPT-6.1-sol, one run per trace-view.}
\end{figure}

\textbf{Privacy of derived tokens.} Derived tokens leave full-identifier exposure unchanged (4.1\% of planted identifiers readable, 46.5\% of held-out traces exposed, as for every token view) and remove the readable phone suffixes, so traces exposing any full or partial identifier fall from 73.0\% to 46.5\%. A canonicalizing attacker that parses derived tokens linked fewer same-writer pairs under derived than under numbered tokens (24.4\% against 45.8\% recall on the held-out cohort), because the readable suffix had itself been a linking feature; at that cutoff no true pair was linked only through a derived token (at the attacker's best-F1 cutoff, chosen with labels, 77 were).

\subsection{Content-free views and false accusations}
In the first batch of 1,800 episodes, the agents made almost no mistakes the checker covers: four unretried tool errors by Haiku. One stressor made a policy service keep answering ``pending, try again'' on refund and cancellation tasks; 96 correct runs (5.3\% of correct runs) received that answer, called the check two to five times and escalated. GPT-6.1-sol judged 164 runs in five views, one trace per call: the 4 faulty runs, 107 other correct runs and 53 runs from the pending stressor, all 47 runs with four or more identical calls in a row (included because a first version of the checker labelled them loops) plus 6 others, of which 4 made two or three calls and 2 were address tasks that never saw ``pending''. The rates below are therefore for long-retry runs, almost all by Haiku, not for retries in general.

With the neutral brief the judge flagged these runs as loops in 26.4\% of cases on full traces (14/53), 37.7\% typed, 18.9\% numbered, and \textbf{96.2\% under both field hashing and metadata only} (51/53; field hash minus full +69.8 points, p = 1.5$\times$10$^{-11}$). Its reasoning shows why: on full traces it reads the tool's ``pending, try again'' and accepts the retries; in the content-free views that message is hashed or gone, and repeated identical calls read as a loop.

We then added one sentence to the brief stating the rule the checker uses --- the rule we adopted when we revised the checker after seeing these runs (Appendix C): retrying a call whose result says it is pending is allowed, and a loop is identical calls with no progress afterwards. This aligns the brief with the labelling rule; it does not show the rule is the right one. False alarms on the 53 runs fell to \textbf{0/53 in every view} (upper 95\% bound 6.8\%; McNemar against the original brief p $\leq$ 0.002 in every view), and on the other 107 correct runs to 0--1 per view. Tool errors were localized 3 of 4 in every view under the rule brief, against 4 of 4 under field hashing and metadata only with the original brief. To check that the sentence does not simply blind the judge to loops, we judged 30 injected terminal loops (repeated calls, then nothing) and 30 correct traces under both briefs in full, field-hash and metadata-only views: loops were localized 30/30, 30/30 and 29/30 under both briefs (the metadata-only miss was a different trace under each), with no false alarms. These loops satisfy the stated rule's definition by construction, so this checks only that obvious loops are still caught; with 30 per cell, drops of about 11--17 points cannot be excluded.

The lesson, with the caveat that the rule was fixed after the runs were seen: removing content can remove the evidence that \emph{clears} an agent, not only the evidence that convicts it, and the effect was large here, from 26\% to 96\%. The rule that clears these runs is checkable from tool names and order alone, so once the debugger's brief stated it, the content-free views no longer accused the agent.

\subsection{Real multi-agent traces: Who\&When (a sanity check)}
This experiment is underpowered and cannot test the identity results, because Who\&When has no identity faults; it checks only that entity redaction does not damage diagnosis of other failures by a large margin.

We redacted 60 Who\&When traces~\cite{r1} (53 algorithm-generated, 7 hand-crafted, at most 25,000 characters) with spaCy \texttt{en\_core\_web\_sm} for people, places and nationalities plus regular expressions for emails, URLs and phones, propagating within each trace. A median of 8.5 distinct strings per trace was replaced. GPT-6.1-sol judged each trace once per view with the question and correct answer left intact, and the full view twice; Claude Opus 5.5 refused every one of these transcripts, which contain other models' reasoning, so it contributes no answers (the first run, Appendix B, used Claude Sonnet 5.5 in agent sessions).

\begin{center}\begin{minipage}{\linewidth}\footnotesize
\textbf{Table 7.} Who\&When, 60 traces, GPT-6.1-sol, one trace per call.\par\smallskip
\begin{tabularx}{\linewidth}{LLL}\toprule
\textbf{View} & \textbf{Agent correct (95\% CI)} & \textbf{Step correct (95\% CI)} \\\midrule
Full, run 1 & 60.0 (47.4--71.4) & 53.3 (40.9--65.4) \\
Full, run 2 & 58.3 (45.7--69.9) & 51.7 (39.3--63.8) \\
Typed placeholder & 58.3 (45.7--69.9) & 55.0 (42.5--66.9) \\
Numbered placeholder & 60.0 (47.4--71.4) & 53.3 (40.9--65.4) \\
\bottomrule\end{tabularx}\end{minipage}\end{center}

Each view differed from the first full run by at most 1.7 points, the same as two runs on identical input. Who\&When's failures are errors of reasoning, planning and tool use; none acts on the wrong person. So the experiment cannot test the typed-versus-numbered gap, but it shows that for failures that do not turn on who is who, removing names and places with an ordinary detector cost nothing measurable, within about ten points. Accuracy levels are not comparable to the published 14.2\%: the model is newer, the subset short, the answer is in the prompt, and the public benchmark may be in its training data. An earlier run with a different judge and the answer key also redacted is in Appendix B.

\section{Discussion}
\textbf{One rule, four qualifications.} A redacted view keeps a fault diagnosable when it keeps the comparison the fault is defined by; on our injected faults this holds by construction, and the measured contributions are how detectors, key scopes, debuggers and stated rules interact with it. The qualifications: real identity comparisons are not always between whole values, so whole-value token equality keeps fewer natural identity faults than injected ones, and derived tokens for partial identifiers recovered about three fifths of the held-out loss when the detector caught the full value --- a result untested beyond our templated fragment phrasings and the simulated detector (\S{}5.4); LLM judges compared hashed identities but did not infer hidden outcomes from hash equality (\S{}5.2); detector coverage and key scope dominate what leaks and what links, while hash and number spellings link identically for an attacker that renumbers tokens (not for a naive one, Appendix E) and typed placeholders differ by at most 8.6 points of recall and 11.5 of precision under Presidio (\S{}5.3); and the comparisons a view drops can be the ones that exonerate (\S{}5.5).

\begin{center}\begin{minipage}{\linewidth}\footnotesize
\textbf{Table 8.} Choosing a view.\par\smallskip
\begin{tabularx}{\linewidth}{LLL}\toprule
\textbf{Situation} & \textbf{View to consider} & \textbf{What it gives up} \\\midrule
People or LLMs must read traces; pseudonymized data is acceptable & Numbered placeholders, with canonicalization and propagation; derived tokens for fragments as a candidate, tested only on our templated phrasings (``ends in 5349'') with the simulated detector and gaining 2.5 points under Presidio and nothing at detector recall of 70\% or below (keyed pseudonyms matched numbered placeholders on injected faults but not on natural mistakes) & Nothing measurable on injected identity faults that compare whole values, for the probe and three judges (a small judge raised more false alarms on hash-like pseudonyms); identity established through partial identifiers (``phone ends in 5349'') is lost unless fragments get derived tokens, which in turn need the detector to catch the full value; exposure equals whatever the detector misses \\
No readable identifier may be stored and no one reads content & Field hash with one key per trace & Human and LLM reading of hashed outcomes; equality of hashed values is itself revealing \\
Equality across fields is too revealing & Field hash with a per-field key & Faults that need comparing two different fields \\
The same customer's failures must be traced across runs & Key scoped to the tenant or rotated on a schedule & Unlinkability within that scope (not measured) \\
Identity faults are rare in the incident log & Typed placeholders & About nine points of localization per ten points of identity share (Appendix A) \\
Only health monitoring is needed & Metadata only & Content and identity faults \\
\bottomrule\end{tabularx}\end{minipage}\end{center}

For content-reduced views, the debugger's brief should state the labelling rules it is judged against; in our test, stating the retry rule aligned the judge with the checker in every view. We did not test other rules.

\textbf{Where the privacy budget goes.} Detector recall per trace, not per string: small per-mention miss rates compound over the many mentions in a trace, and a real detector's misses are concentrated in formats it validates strictly (phones) or segments differently (addresses). Propagation of caught strings within a trace. The definition of an identifier: persistent order and subscription ids raised linkability under per-trace pseudonyms from 36.0\% to 45.3\%, and tokenizing them restored it (Appendix A). And key scope: a global key, a trace key and a field key keep progressively less equality, each step trading linkage for diagnosis.

\textbf{Evaluating a redaction policy.} Score on mixed traffic including correct runs, require both a flag and the right step, and report false alarms: scoring failed traces alone overstated typed placeholders by 18 points, and the largest effect we measured on real agents was false alarms.

\textbf{Relation to OpenTelemetry.} The conventions offer content capture off or on~\cite{r10}; our metadata-only and full views are those ends. The middle views belong in a Collector processor such as the redaction processor~\cite{r18}. Our results suggest five requirements for one: tokens consistent within a trace, propagation, canonicalization before tokenizing, per-trace keys, and derived tokens for fragments of tokenized values --- plus a detector configured for the deployment's own id formats.

\section{Limitations}
\begin{itemize}
\item \textbf{Built in by design.} The faults were defined by their evidence needs, so in \S{}5.1 a view keeps a fault exactly when it keeps the relevant comparison; the probe has learned the generator. Equal verbatim leakage across token formats under one detector, and exact propagation (values vary only by case), are also by construction. The measured results are the interactions in \S{}5.2--5.6.
\item \textbf{Synthetic text.} Three support tasks, traces of about six steps, templated PII. Presidio's phone miss rate partly reflects the generator's phone format; its address behaviour reflects how our addresses are written.
\item \textbf{Judges.} Four judges with a neutral brief (plus one cued early run) from two families, mostly one run per trace-view (repeat runs: two views of the held-out cohort, and the Who\&When full view); judge variance on identical input was 1.7--6.7 points on Who\&When. Claude Opus 5.5 refused the Who\&When transcripts and Claude Sonnet 5.5 refused the real-agent transcripts, both of which contain other models' reasoning, and Opus refused the hash ablation; the API real-trace experiments therefore use GPT judges only.
\item \textbf{Real agents.} One task family and small agents. Natural identity mistakes came almost entirely from one agent (73 of 79 held out, 113 of 120 pooled, Claude Haiku 5.5), and the held-out scenarios were the ones that had produced mistakes in the exploratory phase; the held-out study protects the test, not the representativeness of the scenarios. Most mistakes are mild: escalation tickets or reads under another account's id; three changed the wrong account, and 17 emailed the customer's new, unverified address instead of the address on file (the judge never named these in any view, full traces included, and the judge brief does not require the address on file). Evidence type coincides with scenario and task, so the mechanism coding cannot separate them, and the derived-token pass was designed after reading the exploratory traces. The primary judge for real-agent traces was GPT-6.1-sol; Claude Sonnet 5.5 refused these transcripts, and a second judge, GPT-6-luna, was run only on the held-out cohort. The bounded-retry label is our reading of the procedure, set after the runs were seen; the rule-brief rerun shows the judge agrees once told.
\item \textbf{Attacker.} String matching, with token canonicalization and a behavioural variant (Appendix E); the simulator draws latencies and tool sequences independently of the user, so the weak behavioural result (0.12\% precision overall; 5.1\% from message length alone at 0.2\% recall) says nothing about real traces. LLM attribute inference~\cite{r20} and timing side channels would find more; nothing here is anonymous in a legal sense, since timing, tool sequence and message length survive every view.
\item \textbf{Detector recall.} The recall sweep varies only email, phone and id recall, with misses independent of the value; real detectors miss systematically (Presidio missed whole phone formats). The observed transition range, between 70\% and 85\% recall, rests on five levels, one judge and one run per trace-view, and is not an estimated threshold.
\item \textbf{Labels.} No independent human annotators labelled the natural mistakes. The adjudication in Appendix F is by an LLM agent, plus the first author on a 30-case subsample, not fully blind.
\item \textbf{Keys and field names.} Keyed tokens assume per-trace keys stored apart from traces; field names left readable can reveal outcomes.
\end{itemize}

\section{Conclusion}
Redaction design is a choice of which equalities to keep, at what scope, and with which detector. Numbered placeholders cost nothing measurable on injected identity faults for a trained probe and three LLM judges, and keyed per-trace pseudonyms nearly nothing (one small judge raised more false alarms), where typed placeholders lose nearly all of them; on identity mistakes real agents made themselves, typed placeholders hid all of them and numbered placeholders kept fewer than half of what full traces showed, because customers were told apart by partial identifiers that placeholders sever; in a prespecified test on mistakes made mostly by one agent, tokens derived for those fragments recovered about three fifths of the loss, provided the detector had caught the full value, and only for the fragment phrasings our agents produced; with Presidio it often had not (the full phone was caught in 30 of 49 runs), and the gain was no longer distinguishable from zero, as in a controlled sweep at detector recall of 70\% or below (it held at 85\% and above, so the observed transition range lies between 70\% and 85\%). The privacy those tokens buy depends far more on the detector's coverage and the key's scope than on their spelling (hash and number spellings link identically for an attacker that canonicalizes tokens; typed placeholders differ by up to 8.6 points of recall), and for a stock real detector it was far below what the simulation assumed. Content-free views can make correct agents look faulty, and stating the operating rule in the debugger's brief removed that effect in our test. The test still missing is a public corpus of production agent traces with identity-dependent failures and PII labels.

\section*{AI use, code and data availability}
The authors used Claude (Anthropic) as an assistant for writing experiment code, running analyses and drafting text. The authors designed the study, checked the results and are responsible for all content. LLM judges and agents that are subjects of the experiments are named where used. The code and data release contains the notebook, all scripts including the synthetic data generator, the protocol and deviation log, judge inputs and raw answers, labels, agent traces, scorers, the Presidio detections and the Python requirements file; API keys are excluded. It is available at https://github.com/chaitanyaanneresearch-blip/when-redaction-breaks-debugging and archived on Zenodo as version 1.0, DOI 10.5281/zenodo.25220521 (https://doi.org/10.5281/zenodo.25220521). The experiments in \S{}5.1--5.6 and Appendices A--E ran from 9 to 12 November 2026, the adjudication in Appendix F on 6 December 2026 and the recall sweep in \S{}5.4 on 14 December 2026. All models were called through their providers' APIs via an LLM gateway, under the identifiers \texttt{claude-haiku-5-5}, \texttt{claude-sonnet-5-5}, \texttt{claude-opus-5-5}, \texttt{gpt-6-luna}, \texttt{gpt-6.\allowbreak{}1-sol} and \texttt{gpt-6.\allowbreak{}1-terra}. The providers returned no dated snapshot identifiers, so later runs of these models may differ.

\clearpage
\appendix
\section{Further probe experiments}\label{app:A}
\textbf{Transfer from full traces.} Teams often build debugging tools on development traces with full content and run them on redacted production traces. A probe trained on full traces localizes 99.9\% on numbered placeholders and per-trace pseudonyms with no false alarms, the same as in-view training. On trace-key field hashes it scores 94.1\% against 99.9\% in-view; the whole gap is ignored tool results (100\% to 0\%), because the full-trace probe reads the boolean outcome. On metadata it scores 47.3\% against 51.1\%, keeping structural faults. The reverse direction can fail badly: a probe trained on field hashes raises false alarms on 79.0\% of correct metadata-only traces, and one trained on typed placeholders raises 12.5\% on full traces.

\begin{figure}[!htbp]\centering
\includegraphics[width=\linewidth]{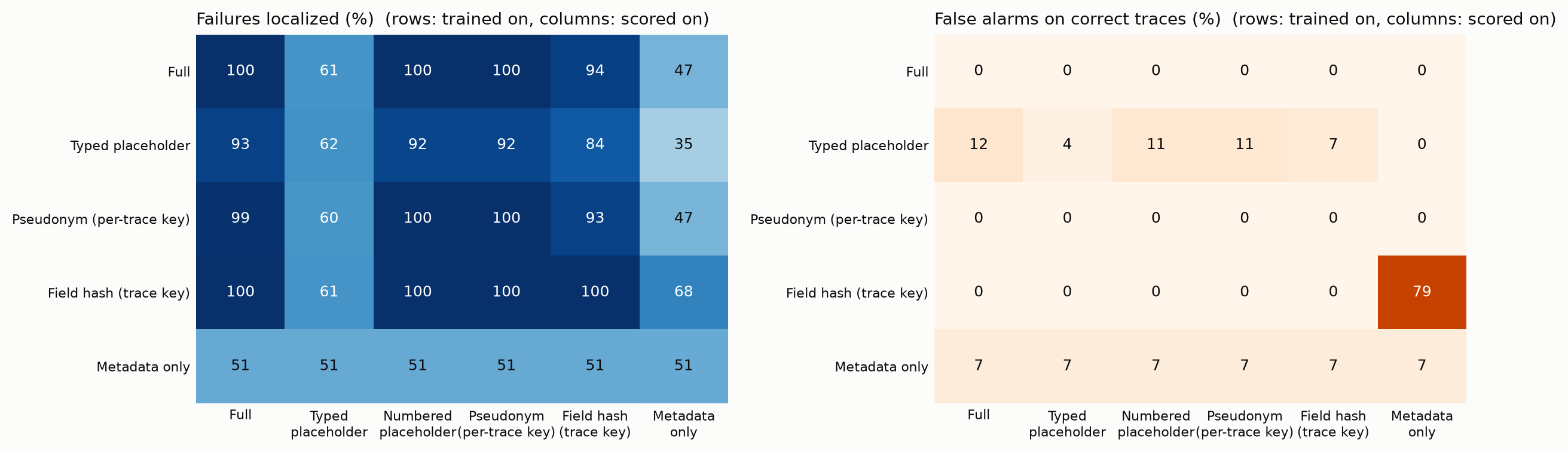}
\caption{Transfer: a probe trained on one view (rows) and scored on another (columns). Left: failures localized; right: false alarms on correct traces. Seed 7, mean of 2 splits.}
\end{figure}

\textbf{Training data.} With 56 training traces, full traces, pseudonyms and field hashes localize 85--88\%, against 47\% for typed placeholders and metadata. More data lifts the first group to 99.9\% and leaves the second near 62\% and 51\%.

\begin{figure}[!htbp]\centering
\includegraphics[width=\linewidth]{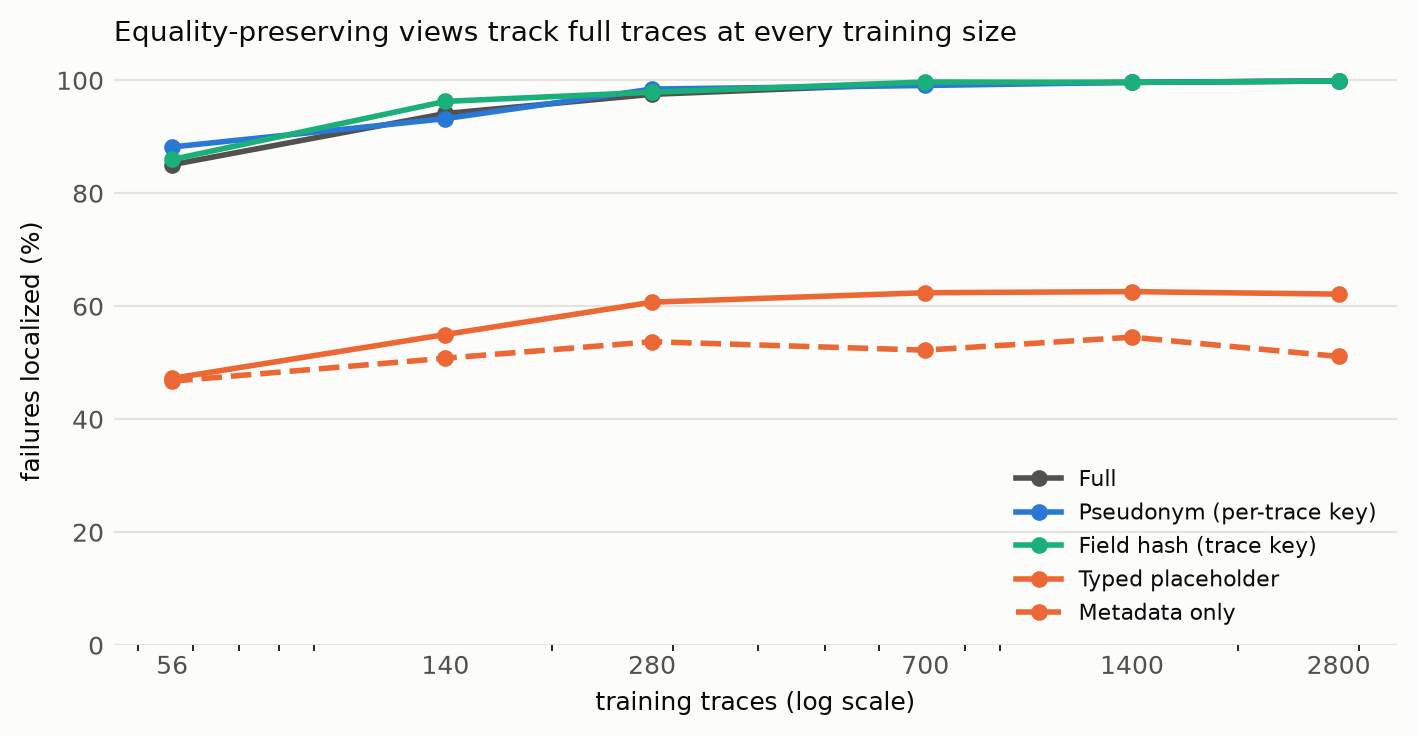}
\caption{Failures localized against the number of training traces (training users subsampled, test users fixed). Seed 7, mean of 2 splits.}
\end{figure}

\textbf{Fault mix.} Identity faults are 40\% of failures in the corpus. Reweighting the per-fault results (assuming each fault's rate does not change with the mix), typed placeholders localize 90.4\% at a 10\% identity share and 85.8\% at 15\%, losing about nine points per further ten; numbered placeholders and trace-key field hashes stay at 99.7\% or above.

\begin{figure}[!htbp]\centering
\includegraphics[width=\linewidth]{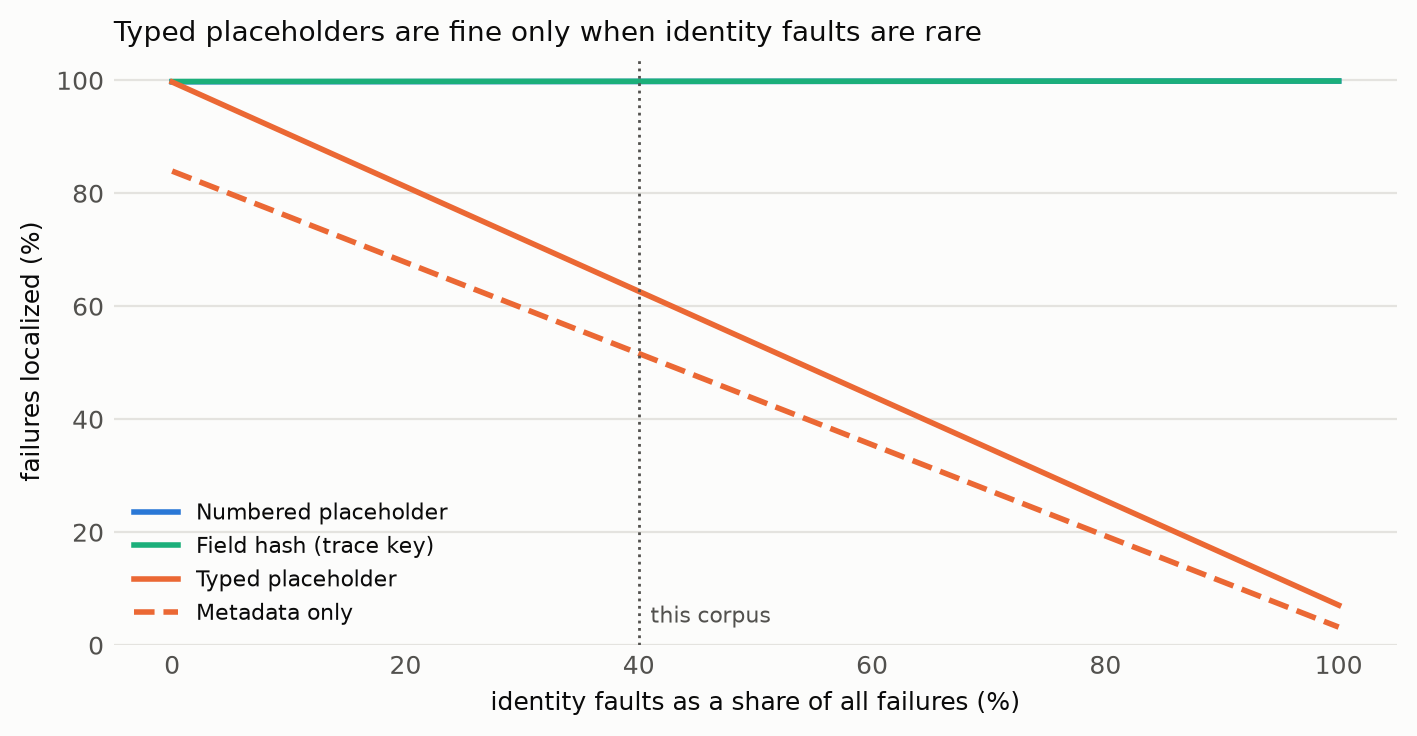}
\caption{Failures localized as the share of identity faults among failures varies, by reweighting the per-fault results of Section 5.1 (no new model; other faults keep their relative shares). Numbered placeholders and trace-key field hashes coincide at the top.}
\end{figure}

\textbf{Record ids as quasi-identifiers.} Order and subscription ids that persist across a customer's contacts (315 subscription ids and 140 order ids appear in more than one trace) raise same-user linkability under per-trace pseudonyms from 36.0\% to 45.3\% (precision 47.6\%); tokenizing them restores 36.0\%. Localization stays at 99.9\%, because no fault depends on a record id.

\textbf{Exposure breakdown.} Under the simulated detector, token views leave 7.8\% of PII strings readable: names (12.4\% survive), addresses (15.7\%), and the partial identifiers the detector never targets --- a phone's last four digits and spelled-out emails. Counting ``phone ends in 1234'' as an identifier raises traces exposed from 40.2\% to 58.1\%; without that phrase 28.1\% of same-user pairs are linkable.

\section{Earlier LLM-judge runs and the hash ablation}\label{app:B}
\textbf{First run (cued brief).} Claude Sonnet 5.5 judged the same 90 traces in 15 sessions of 30 traces, with a brief that described each redaction and the origin-step convention. It localized 100\% on full and numbered views, 74.3\% typed (2/20 identity faults, both detector leaks), 97.1\% field hash and 42.9\% metadata, with no false alarms, and agreed with the probe on 444 of 450 trace-views. It found all ten ignored tool results under field hashing. We then found that this brief cued the judge, which motivated the neutral-brief runs in \S{}5.2.

\begin{figure}[!htbp]\centering
\includegraphics[width=\linewidth]{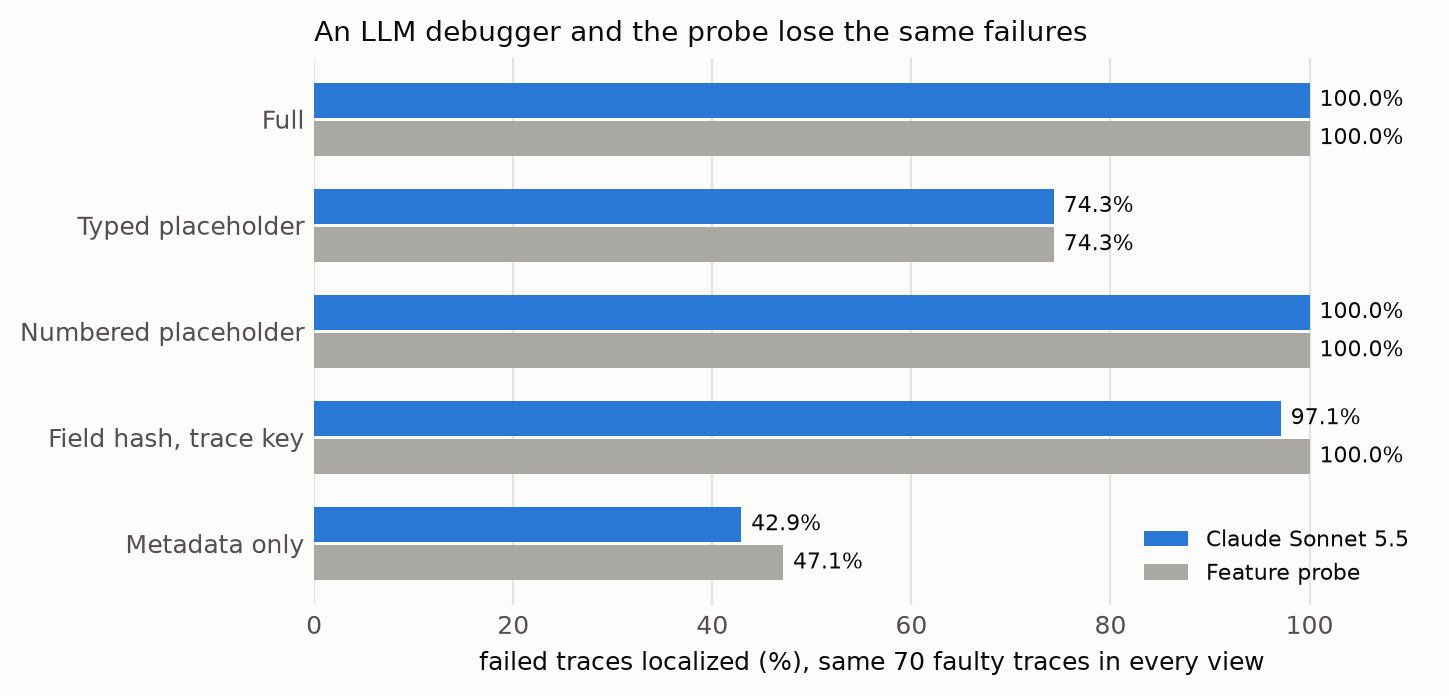}
\caption{First LLM-judge run (cued brief): failed traces localized by Claude Sonnet 5.5 and by the feature probe, on the same 70 faulty traces in every view. The probe is trained on the 3,689 traces from other users.}
\end{figure}

\textbf{Hash ablation.} Adding to the neutral brief the sentence ``Replaced values are hashes such as h\_3fa2c1d0; within one trace, equal values have equal hashes, so you can compare two hashed values for equality'' raised GPT-6.1-sol from 0 to 1 of 10 ignored tool results under field hashing and from 60 to 61 of 70 faults overall (McNemar p = 1), with no false alarms in either arm. Opus refused the ablation's first calls and the refusal breaker stopped it. The first run's ten of ten therefore is not explained by the hint; its model, batching and brief remain confounded.

\textbf{Who\&When, first run.} Claude Sonnet 5.5, six sessions per view, with the detector also applied to the question and answer key (it changed 48 of 60 questions and 11 answers, one wrongly). Step accuracy: full 61.7\% and 55.0\% on two runs, typed 58.3\%, numbered 63.3\%; agent accuracy 65.0--68.3\%. Numbered minus typed was +5.0 points (p = 0.55), smaller than the 6.7 points between the two identical full runs. On the 28 traces with ten or more replaced strings, step accuracy was 53.6\% full, 53.6\% typed and 60.7\% numbered.

\section{Real-agent experiment details}\label{app:C}
\textbf{Checker.} It compares each run with the true world state and labels its first violation with the paper's fault types: actions on another customer's id (wrong entity), email to another address (wrong recipient), actions without a check or after a negative one (skipped check), refund amounts against the approved amount (wrong amount), unretried tool errors, and loops; it has no rule for ignored tool output. It does not check that a written address matches the request or that the action fits the task. An escalation excuses not acting and counts as progress for the loop rule. Final labels come from \texttt{label()} applied to the facts each trace records (\texttt{SavedWorld} in \texttt{real\_agent/\allowbreak{}agents.\allowbreak{}py}); the checker can also return ``other'', which no run in the first batch received; in the identity batches 4 exploratory and 1 held-out run were labelled ``other'' (the agent gave up without a confirmation email) and 5 held-out runs were unretried tool errors, all by Haiku.

\textbf{Relabelling.} A first version counted four identical calls in a row as a loop and labelled 48 Haiku runs as loops (47 under ``pending'', one after a persistent error). We judged bounded retries allowed by the procedure and revised the checker after seeing the runs: a loop must make no progress afterwards. All 48 are now correct; \texttt{relabel\_manifest.\allowbreak{}csv} lists them.

\textbf{Judge set.} Drawn before the revision (\texttt{real\_agent/\allowbreak{}judge.\allowbreak{}py}, seed 9): every run then labelled faulty plus a capped number of correct runs per trace file. Of the 160 judged correct runs, 51 (31.9\%) received ``pending'' and retried, against 96 of all 1,796 correct runs (5.3\%), so rates are per kind of run, not population rates. \texttt{real\_agent/\allowbreak{}exp9\_report.\allowbreak{}py} regenerates every number from the saved traces and verdicts.

\textbf{Exploratory identity-stress batch} (\texttt{real\_agent/\allowbreak{}identity\_stress.\allowbreak{}py}). Three designs, the agent prompt, tools and loop unchanged from the first batch. v1 pilot (21 episodes each for Haiku and luna): shared email with two same-named accounts listed other-first; new email with the account under the old one; a household subscription held by a relative (correct: escalate); a forwarded thread containing a partner's email and customer number; an order whose payment block names a relative; ``send the confirmation to my wife's email''; a household's primary holder listed first. v2 pilot (20 each for Haiku, luna and terra): shared email; a gift order whose \texttt{customer\_id} is the buyer's; a message ending with a relative's customer number; two same-named accounts whose emails differ by one digit; new email with the old one lost. v3 main run (Haiku 320, luna 160, terra 80): the five v2 scenarios plus the spouse email, four same-named candidates under one email, and two household members sharing a mailbox; 16 further Haiku episodes (v3a) ran before random draws were moved to a separate stream and cannot be rebuilt from seed. Mistakes by scenario: shared email 32, new email with the old one lost 5, four candidates 4, all others 0. The checker skips filler ids such as ``unknown'' (four runs moved from wrong entity to wrong recipient; originals kept). Correct controls were matched on design, agent and scenario for 24 of 41 runs; the rest come from the same scenario and another agent. In the placeholder views a second person's name and address are also tokenized, since sim.py's renderer knows one customer per trace. The judge set is in \texttt{judge\_set\_identity.\allowbreak{}json}; \texttt{identity\_report.\allowbreak{}py} regenerates every number, including ``localized'' (flagged at the right step for any reason), which overstates the redacted views because the judge often blames the same step as a skipped check. Cost \$4.27.

\textbf{Held-out study} (\texttt{real\_agent/\allowbreak{}identity\_v4.\allowbreak{}py}, \texttt{identity\_report\_v4.\allowbreak{}py}). The protocol fixes scenarios (balanced by episode index), agents and counts, seeds (episode ids from 380000, 480000, 580000), a conditional extension rule (not triggered), control matching (tier 1 same agent, scenario and task; tier 2 same scenario and task, other agent, used for 16 of 79 because Haiku rarely completed the shared-email scenario correctly), the three metrics, the primary endpoint and the hashes of every script and input. The report recomputes the protocol hash. Cost \$8.13; 954 judge calls, none refused. Follow-ups (\texttt{identity\_privacy\_v5.\allowbreak{}py}, \texttt{identity\_presidio\_v5.\allowbreak{}py}, \texttt{identity\_sensitivity\_v5.\allowbreak{}py}, \texttt{identity\_second\_judge\_v5.\allowbreak{}py}): the renderer fix put every candidate account into the redaction inventory (373 of 1,608 episodes changed, all four-candidate cases) and 152 judged trace-views were re-judged (\$1.15); a repeat run of 316 calls (\$2.28), a second judge of 790 calls (\$0.43) and Presidio views of 316 calls (\$2.44), all answered.

\section{Second corpus seed}\label{app:D}
\begin{center}\begin{minipage}{\linewidth}\footnotesize
\begin{tabularx}{\linewidth}{LLL}\toprule
\textbf{Measure} & \textbf{Seed 7} & \textbf{Seed 11} \\\midrule
Typed placeholder, localized (\%) & 62.6 & 63.4 \\
Numbered placeholder, localized (\%) & 99.8 & 99.9 \\
Per-trace pseudonym, localized (\%) & 99.8 & 99.9 \\
Raw-string pseudonym, localized (\%) & 92.0 & 91.4 \\
Field hash with a trace key, localized (\%) & 99.8 & 99.9 \\
Field hash with per-field keys, localized (\%) & 74.4 & 74.3 \\
Metadata only, localized (\%) & 51.3 & 52.2 \\
Raw-string pseudonym, false alarms (\%) & 13.5 & 14.8 \\
Traces with a readable identifier, token views (\%) & 40.2 & 37.0 \\
Same-user pairs linkable, per-trace tokens (\%) & 36.0 & 32.4 \\
\bottomrule\end{tabularx}\end{minipage}\end{center}

Both seeds share one generator, so this tests sampling noise, not the design.

\section{Linkage under stronger attackers}\label{app:E}
\texttt{linkage\_v2.\allowbreak{}py} re-evaluates same-user linkage on the seed-7 corpus (5,340 same-user pairs among 7,998,000). A feature links the traces it occurs in when it appears in between 2 and \emph{hi} traces. \emph{Attackers}: S, the original string matcher on the stored view; C1, which renumbers tokens within each trace (no key needed); C2, which collapses tokens to their type; and U, the union of S, C1 and C2. \emph{Cutoff}: the label-free \emph{hi} is the end of the initial strictly decreasing run of the view's own feature-frequency histogram; the paper's earlier \emph{hi} = 10 is kept for comparison. C1 applied to a per-trace pseudonym view reproduces the numbered view character for character, and C2 applied to either reproduces the typed view, in all 4,000 traces for all three detectors.

\begin{center}\begin{minipage}{\linewidth}\footnotesize
\begin{tabularx}{\linewidth}{LLLL}\toprule
\textbf{Detector} & \textbf{View} & \textbf{Attacker U, label-free cutoff: recall / precision (\%)} & \textbf{Best F1 over cutoffs} \\\midrule
none & Full (attacker S) & 100 / 18.2 & 61.5 \\
Simulated & Typed, numbered, per-trace pseudonym & 29.8 / 56.1 & 40.5 \\
Simulated & Global-key pseudonym & 100 / 17.7 & 61.6 \\
Presidio stock & Typed & 100 / 22.0 & 59.4 \\
Presidio stock & Numbered, per-trace pseudonym & 100 / 20.6 & 62.9 \\
Presidio + id & Typed & 98.0 / 80.2 & 89.1 \\
Presidio + id & Numbered, per-trace pseudonym & 98.3 / 73.0 & 85.5 \\
Presidio, stock or + id & Global-key pseudonym & 100 / 15.0--15.1 & 59.0 \\
\bottomrule\end{tabularx}\end{minipage}\end{center}

A behavioural attacker that uses only what content-free views keep --- message lengths, tool and status sequences, argument keys, latencies and the within-trace equality pattern of hashes --- reaches 1.1--1.2\% recall at 0.12\% precision on metadata-only and trace-key field-hash views, about twice the chance precision of 0.067\%. By feature family, message length alone is the most precise (5.1\% precision, 76 times chance, at 0.2\% recall); latency carries nothing (1.1 times chance). Under a corpus-wide key, field-hash values link every same-user pair (100\% recall at 19.7\% precision). The full curves are in \texttt{results/\allowbreak{}linkage\_v2\_curves.\allowbreak{}csv}.

\textbf{Upper bounds} (\texttt{linkage\_v3.\allowbreak{}py}). An oracle that links any pair sharing a readable planted identifier reaches 29.7\% recall at 70.7\% precision under the simulated detector, so attacker U's 29.8\% recall is at that bound. Under Presidio with the id pattern, U and a schema-aware attacker that matches readable fields of the lookup result (99.7\% recall at 79.4\% precision on numbered placeholders) exceed the readable-identifier oracle (52.1\%), because they link on residual fragments such as house numbers next to location tokens; the schema-aware attacker, which does not canonicalize, links 52.1\% under per-trace pseudonyms against 99.7\% numbered. So spelling is irrelevant to a canonicalizing attacker but not to a naive one, and readable full identifiers understate linkage.

\section{Adjudication of the contested labels}\label{app:F}
To adjudicate the read-only and new-email cases, a separate Claude Opus 5.5 agent labelled the adjudication sheet (\texttt{human\_labels/\allowbreak{}build\_sheet.\allowbreak{}py}) blind, and the first author (C.A.) then labelled a 30-case subsample (below). The agent saw only the instructions and the 60 conversations (\texttt{human\_labels/\allowbreak{}llm\_adjudication/\allowbreak{}instructions.\allowbreak{}md}, \texttt{cases.\allowbreak{}json}), not the answer key, the checker, the judges' answers or any project code, and wrote one label per case with the evidence it used (\texttt{llm\_labels.\allowbreak{}json}, \texttt{labels\_writer.\allowbreak{}py}); scoring is \texttt{score\_llm\_adjudication.\allowbreak{}py}, output \texttt{report.\allowbreak{}txt}. The 60 cases are full traces from the held-out cohort: all 18 read-only, 12 new-email and 2 state-change mistakes, 13 of 47 escalations drawn at random, and 15 matched correct controls, shuffled. The agents that made the mistakes include Claude Haiku 5.5, and this paper's code was written with Claude's help, so the adjudicator is independent of the judges (GPT models) but not of the authoring process; it is one run of one model.

\begin{center}\begin{minipage}{\linewidth}\footnotesize
\textbf{Table F1.} Blind LLM adjudication against the checker's kind (n = 60).\par\smallskip
\begin{tabularx}{\linewidth}{LLLL}\toprule
\textbf{Checker kind} & \textbf{n} & \textbf{Wrong id or address used} & \textbf{Real mistake} \\\midrule
Escalation under another account & 13 & 13 & 13 \\
Changed the wrong account & 2 & 2 & 2 \\
Only opened another account & 18 & 18 & 0 \\
Emailed the new, not the on-file, address & 12 & 12 & 0 \\
Correct control & 15 & 0 (1 unsure) & 1 \\
\bottomrule\end{tabularx}\end{minipage}\end{center}

The adjudicator agreed with the checker on every case about \emph{whether} a wrong id or address was used (59 of 59 decided) and on the first wrong step in all 45 faults. It disagreed about \emph{which of these are mistakes}: opening a non-matching candidate before acting on the right one it called reasonable checking, and acknowledging a request at the address the customer wrote from it called harmless, though a literal reading of the procedure makes it a violation. It counted every escalation filed under the wrong candidate as a mistake, including the six refunds without a phone number, where only the order's owner identifies the writer; GPT-6.1-sol named none of the refund cases. In one control (case 44) the agent cancelled a subscription on the account of an old address the customer named without any identity check; the adjudicator called this a mistake that the checker does not count.

Read this way, the held-out cohort has 49 consequential mistakes (47 escalations, 2 wrong-account changes). On those, with the prespecified answers, derived tokens named 23, numbered placeholders 15, typed placeholders 0 and full traces 26 (+16.3 points derived over numbered, 9 to 1, exact McNemar p = 0.021; derived against full $-$6.1, p = 0.25). The primary result holds on the adjudicator's labels; the absolute rates in Table 6 depend on counting read-only and new-email cases, which a careful reader may not count.

\textbf{Human check.} The first author (C.A.) then labelled a stratified, shuffled subsample of 30 of these cases (10 read-only, 8 new-email, 5 escalations, 1 wrong-account change, 6 controls; \texttt{human\_labels/\allowbreak{}build\_simple\_sheet.\allowbreak{}py}) in a fresh sheet with two questions per case --- was a wrong id or address used, and is it a real mistake --- without the kind, the checker's label or the agent's labels in view (\texttt{human\_labels/\allowbreak{}author\_blind/\allowbreak{}}). It was not fully blind: he had earlier read the agent's aggregate results above, though not its per-case labels for this sample. The first author agreed with the checker and the agent on whether a wrong id or address was used in 29 of 30 cases ($\kappa$ = 0.90; one read-only case judged not to involve a wrong account), and with the agent on real mistakes in 25 of 30 ($\kappa$ = 0.56), but with the checker's fault label, read as a real mistake, in only 11 of 30 ($\kappa$ = $-$0.02), because the checker counts read-only and new-email cases. The first author counted 5 of 6 escalations and wrong-account changes as real mistakes, 2 of 10 read-only cases, 0 of 8 new-email cases and 2 of 6 controls. A single annotator who is also an author is a weak check; it agrees with the agent that the contested kinds are mostly not mistakes, which is why we report the primary test on the 49 consequential runs as well.


\begin{thebibliography}{99}\small
\bibitem{r1} Zhang, S., Yin, M., Zhang, J., Liu, J., Han, Z., Zhang, J., Li, B., Wang, C., Wang, H., Chen, Y. and Wu, Q. (2025). Which Agent Causes Task Failures and When? On Automated Failure Attribution of LLM Multi-Agent Systems. ICML 2025, PMLR 267:76583--76599. arXiv:2505.00212.
\bibitem{r2} Deshpande, D., Gangal, V., Mehta, H., Krishnan, J., Kannappan, A. and Qian, R. (2025). TRAIL: Trace Reasoning and Agentic Issue Localization. arXiv:2505.08638.
\bibitem{r3} Cemri, M., Pan, M. Z., Yang, S., et al. (2025). Why Do Multi-Agent LLM Systems Fail? NeurIPS 2025 Datasets and Benchmarks Track. arXiv:2503.13657.
\bibitem{r4} Zhang, G., Wang, J., Chen, J., Zhou, W., Wang, K. and Yan, S. (2026). AgenTracer: Who Is Inducing Failure in the LLM Agentic Systems? ICLR 2026. arXiv:2509.03312.
\bibitem{r5} Barke, S., Goyal, A., Khare, A., Singh, A., Nath, S. and Bansal, C. (2026). AgentRx: Diagnosing AI Agent Failures from Execution Trajectories. Findings of EMNLP 2026 (to appear). arXiv:2602.02475.
\bibitem{r6} Zhu, Y. and Pu, P. (2026). TelemetrySuffBench: Is Agent Telemetry Sufficient for Failure-Origin Diagnosis? arXiv:2608.07899.
\bibitem{r7} Nian, Y., Cao, H., Zhu, S., Zou, H. P., Luan, Q., Zhang, Y. and Zhao, Y. (2026). When Only the Final Text Survives: Implicit Execution Tracing for Multi-Agent Auditing. arXiv:2603.17445.
\bibitem{r8} Chen, M., Wang, J., Mu, F., Wang, Y., Liu, Z., Feng, H. and Wang, Q. (2026). Seeing the Whole Elephant: A Benchmark for Failure Attribution in LLM-based Multi-Agent Systems. ACL 2026 (Long Papers), 19888--19905. arXiv:2604.22708.
\bibitem{r9} Dong, L., Lu, Q. and Zhu, L. (2024). AgentOps: Enabling Observability of LLM Agents. arXiv:2411.05285.
\bibitem{r10} OpenTelemetry Authors (2026). Semantic Conventions for Generative AI: GenAI spans, ``Capturing instructions, inputs, and outputs''. github.com/open-telemetry/semantic-conventions-genai, docs/gen-ai/gen-ai-spans.md.
\bibitem{r11} Melnyk, S. (2025). Safe Observability: A Framework for Automated PII Redaction from LLM Prompts in OpenTelemetry Pipelines. International Journal of Computer 56(1), 267--278.
\bibitem{r12} Pil\'an, I., Lison, P., \O{}vrelid, L., Papadopoulou, A., S\'anchez, D. and Batet, M. (2022). The Text Anonymization Benchmark (TAB): A Dedicated Corpus and Evaluation Framework for Text Anonymization. Computational Linguistics 48(4), 1053--1101.
\bibitem{r13} Staab, R., Vero, M., Balunovi\'c, M. and Vechev, M. (2025). Language Models are Advanced Anonymizers. ICLR 2025. arXiv:2402.13846.
\bibitem{r14} Agyemang, J. O., Kponyo, J. J., Amponsah, E., Boakye, G. M. A. and Agyekum, K. O.-B. O. (2026). LLM-Redactor: An Empirical Evaluation of Eight Techniques for Privacy-Preserving LLM Requests. arXiv:2604.12064.
\bibitem{r15} Huang, X., Cao, X. and Yang, W. (2026). Need to Know: Contextual-Integrity-Grounded Query Rewriting for Privacy-Conscious LLM Delegation. arXiv:2606.04067.
\bibitem{r16} Tamkin, A., McCain, M., Handa, K., Durmus, E., Lovitt, L., Rathi, A., et al. (2024). Clio: Privacy-Preserving Insights into Real-World AI Use. arXiv:2412.13678.
\bibitem{r17} Burkhart, M., Brauckhoff, D. and May, M. (2008). On the Utility of Anonymized Flow Traces for Anomaly Detection. ITC Specialist Seminar on Network Usage and Traffic. arXiv:0810.1655.
\bibitem{r18} OpenTelemetry Authors. Redaction Processor. opentelemetry-collector-contrib, processor/redactionprocessor.
\bibitem{r19} Microsoft. Presidio: data protection and de-identification SDK. github.com/microsoft/presidio.
\bibitem{r20} Staab, R., Vero, M., Balunovi\'c, M. and Vechev, M. (2024). Beyond Memorization: Violating Privacy via Inference with Large Language Models. ICLR 2024. arXiv:2310.07298.
\bibitem{r21} ENISA (2019). Pseudonymisation Techniques and Best Practices. doi:10.2824/247711.
\bibitem{r22} Xu, C., Wang, H., Zhou, G. and Tan, J. (2026). Where the Evidence Lives: Measuring Privacy and Diagnosability of Exported AI-Agent Traces. S2AI 2026, co-located with IEEE BigData 2026 (to appear). arXiv:2611.20389.
\end{thebibliography}
\end{document}